%% file: main.tex
\documentclass[journal]{IEEEtran}
\usepackage[T1]{fontenc}
\usepackage{amsmath,amssymb,booktabs,tabularx,array,cite,tikz}
\usetikzlibrary{arrows.meta,positioning}
\usepackage[hidelinks]{hyperref}
\newcolumntype{Y}{>{\raggedright\arraybackslash}X}
\title{Tactile World Models for Robotic Grasping and Manipulation}
\author{Mohsen Kaboli,~\IEEEmembership{Senior Member,~IEEE}%
\thanks{Mohsen Kaboli is with RoboTac Lab, Eindhoven University of Technology, Eindhoven, The Netherlands, and BMW Group Center of AI and Invention, Munich, Germany (e-mail: \href{mailto:m.kaboli@tue.nl}{m.kaboli@tue.nl}; website: \href{https://www.robotac.eu}{www.robotac.eu}).}}
\begin{document}
\maketitle
\begin{abstract}
The value of a tactile world model lies in its ability to anticipate the physical consequences of an action while those consequences can still be altered. This review examines action-conditioned contact prediction in robotic grasping and manipulation, relating the prediction problem to mechanical observability, interactive estimation, sensor dynamics and feedback control. Unlike a tactile representation or a reactive contact estimator, a world model must describe how contact evolves under an intended interaction. Its prediction accuracy, however, does not establish a corresponding improvement in manipulation. A structured analysis of 36 experimental comparison groups from 27 primary reports comprises 26 physical, seven offline and three simulation groups. Eight physical comparisons examine specific predictive pathways, forecast horizons or contact-dependent objectives. They establish benefits under particular experimental conditions but do not establish superiority over independently optimized tactile feedback at matched sensing, training and execution resources. The evidence is examined across grasp acquisition and stabilization, in-hand manipulation, non-prehensile interactions and whole-body contact. Particular attention is given to the distinction between mechanical property identification, forecast validity and the consequences of prediction-guided decisions. The review develops criteria for establishing the contribution of tactile world models to stable, accurate and physically constrained manipulation, with implications for active data acquisition, cross-embodiment transfer and multirate control.
\end{abstract}

\section{Introduction}
\IEEEPARstart{M}{anipulation} is an inherently active perception problem. The robot must infer properties of an object while applying the very forces that modify its state. Vision can provide an initial estimate of the geometry and spatial configuration, but friction, effective stiffness, internal load distribution and changing support conditions often become identifiable only through deliberate mechanical interaction. The decision to lift, rotate, push or reposition an object must therefore account not only for what is currently observed, but also for how contact is expected to evolve under the proposed action. Such inference is particularly important when a failure cannot be reversed by subsequent feedback, as in the loss of a fragile object or the application of an excessive assembly force.

Predictive tactile manipulation predates recent large-scale world models. Learned grasp evaluation \cite{calandra}, tactile image prediction within receding-horizon control \cite{tian}, and action-conditioned prediction from magnetic tactile arrays \cite{mandilactp} illustrate distinct approaches to anticipation. Contemporary tactile world and world-action models extend this lineage through multimodal representation learning, sequence prediction and joint action generation. The introduction of these architectures raises an engineering question that cannot be answered through prediction accuracy or a comparison with vision-only control: what is gained by representing future contact explicitly, given the information and control authority already available to the robot?

Previous surveys have addressed tactile sensing and representation \cite{litactile,albinidata}, contact-centric intelligence, physical AI and object manipulation \cite{contactcentric,physical,objectreview}, and world models for manipulation \cite{worldsurvey}. Here, I focus on the mechanisms by which predicted contact can contribute to physical manipulation. The central distinction is between the availability of tactile information, the inference of mechanically relevant state, the prediction of action-dependent consequences, and the selection or correction of actions. These capabilities are complementary but experimentally separable. This distinction also places the author's preceding research in interactive property estimation and predictive tactile perception within a broader body of evidence, without treating related publications as independent replications.

The review makes three contributions. First, it formulates tactile world modeling as a partially observed mechanical interaction problem, accounting for the coupling among object dynamics, robot commands and sensor response. Second, it examines the available manipulation evidence according to the experimentally varied component, rather than grouping all methods that use tactile prediction under a single performance claim. Third, it identifies the conditions under which predictive representations can improve a physical decision, and proposes experimental controls for testing this contribution against strong feedback and direct action-scoring alternatives. The underlying position is that a contact forecast is valuable only insofar as it makes a physically consequential distinction available to the robot at the time a decision must be made.

\section{Scope and evidence collection}
\subsection{Scope and operational boundaries}
The core includes models that forecast future tactile observations, physically interpretable variables informed by touch, or a latent representation of contact evolution, with some role in robotic grasping or manipulation. Action-conditional rollouts distinguish alternatives from a common interaction state. Joint observation--action generators can support useful action prediction without exposing a callable simulator for arbitrary motor commands; the ledger identifies their tested pathway instead of treating generated tokens as proof of counterfactual planning. A scalar grasp score, tactile PD and classical predictive control are relevant comparators. A tactile force field in this setting can be a representation derived from surface deformation and marker tracking, not direct ground truth of contact forces. Distributed touch and task-specific tactile predictive models are included to avoid selecting only recent, visually rich architectures. Wrist-wrench-only control, generic visual world models, purely reactive slip classification, and static tactile recognition are excluded from the core.

\subsection{Retrieval and coding}
The literature was assembled through a targeted critical review of publicly indexed publisher, proceedings, preprint and author repository records, with retrieval updates on 10, 13 and 19 December 2026. Search families combined tactile dynamics and action-conditioned forecasting with contact-rich manipulation, grip control, tactile servoing and model-based learning. Additional searches targeted non-imaging sensing, reactive alternatives and mixed or negative findings. Named-system searches were used to resolve primary sources and revisions. The associated search log records the bounded follow-up queries and candidate dispositions. The dynamic nature of web-indexed retrieval and the absence of independent screening preclude a claim of exhaustive systematic coverage.

Experimental reports were eligible for the comparative analysis if they identified an intervention, comparator and measurable outcome concerning predictive touch, its use in control or training, or a direct alternative. Earlier event prediction and estimation of current contact were retained as boundary cases where they establish relevant control baselines; they were not treated as evidence of action-conditioned rollout. Different interventions reported in one study were recorded separately, while alternative versions of the same experiment were consolidated. Table~\ref{tab:additional} identifies contextual studies for which a comparable experimental intervention was not extracted. The primary-source locators and version information in the evidence tables permit the reported outcomes to be traced to their experimental context.

The unit of analysis is a comparison group defined by a specific intervention and endpoint, not an individual rollout or sensor frame. For example, the same masking intervention applied to USB and Ethernet insertion constitutes one comparison group. Outcomes are classified according to their evaluation setting: physical execution, recorded/offline evaluation or simulation. A prediction evaluated on recorded sensor trajectories remains offline evidence; a policy trained using imagined experience and subsequently evaluated on hardware has a physical endpoint but an offline intervention.

Evidence quality is interpreted according to the specificity of the intervention, preservation of sensing and action authority, training and execution resources, and whether physical outcomes are independently measurable. Same-checkpoint ablations, retrained variants and complete-controller comparisons answer different questions. Timing, statistical units and paired outcomes are retained when reported; missing values are not imputed. The heterogeneous endpoints are presented in their native units rather than combined into a pooled estimate. Preprint status is distinguished from the strength of experimental design. The selection represents an analytical synthesis of identifiable comparisons rather than a census of all tactile world-model experiments.

\begin{table}[!t]
\caption{Coding by the factor changed in the comparator}
\label{tab:codes}
\small
\begin{tabularx}{\columnwidth}{@{}lY@{}}
\toprule
S & Current sensing availability or representation \\
P & Offline predictive performance or use of the action input \\
F & Future-touch pathway or usable forecast horizon during execution \\
C & Complete controller comparison; more than the forecast changes \\
E & Slip-event warning horizon; no rollout of candidate actions \\
M & Physical-model parameterization inside a shared controller \\
O & Offline ranking or policy training with imagined experience \\
T & Transfer evaluated across sensing or embodiment \\
\bottomrule
\end{tabularx}
\end{table}

\input{foundations}
\input{sensing_architecture}

\section{Manipulation Regimes and Interpretation of Evidence}
\subsection{Engineering distinctions behind the comparisons}
The prediction target, the sensor and the policy are separate experimental variables. As discussed in Section~\ref{sec:sensingarchitecture}, resolution, useful bandwidth, mechanical memory and the excitation influence what a transducer can observe. A model trained on tactile images may exploit supervisory information about contact geometry at slower time scales without having enough signal bandwidth to resolve rapid contact transitions. Conversely, a high-rate force estimate need not resolve spatial slip or load distribution. These distinctions motivate contrasting tactile RGB and structured fields from the same optical transducer in C1, and reporting arrays separately when the transducer changes.

Future targets range from a binary contact or slip label to deformation fields, object motion and learned latents. A representation-specific forecasting score should be interpreted against a physical outcome measured independently of that score where possible. If a simulated evaluator and a deployed success metric both favor the same learned proxy, agreement can reflect the proxy rather than a well-controlled measurement of the task. Predicting an object-state trajectory from touch and vision can be valuable even if the output is not itself a future tactile image. C12 illustrates this role: estimates can improve the model's dynamics without changing the feedback law.

\subsection{Grasping and manipulation at different contact scales}
Task intent and contact topology are classified independently. Grasp acquisition and stabilization are not the same as dexterous reorientation relative to the fingers. Nor does prehensile mean fingertip-only: an enveloping arm--torso hold is also prehensile when its contacts retain the object. Conversely, pushing or bracing with the forearm can be non-prehensile and whole-body if movement and support involve multiple links. A humanoid using only a single gripper does not by that fact demonstrate whole-body contact manipulation.

\begin{table}[!t]
\caption{Task regimes and what a forecast must add}
\label{tab:regimes}
\small
\begin{tabularx}{\columnwidth}{@{}p{.30\columnwidth}Y@{}}
\toprule
Regime & Physical question and representative evidence \\
\midrule
Prehensile grasping & Can grip be acquired or retained without excess load? Slip warning and force control \cite{veigaearly,letac,kaboli2016}. \\
Dexterous in-hand & Can the object be reoriented or translated relative to the hand through changes in support contacts? Die reorientation and vision-free rotation \cite{tian,rotating}. \\
Non-prehensile & Can a push, slide, pivot or brace change pose without a retaining grasp? Pushing and tool pivoting \cite{dutta,lloyd2024,shiraiclose}. \\
Whole-arm and whole-body & Can several links share load and preserve support? Whole-arm routing, arm--torso holding, and humanoid carrying \cite{tactic,armleder,murookatact,wtumi}. \\
\bottomrule
\end{tabularx}
\end{table}

Table~\ref{tab:regimes} specifies evidence requirements rather than exclusive categories. For in-hand rotation, Yin et al.~\cite{rotating} demonstrate a useful non-forecast alternative: a model-free policy with distributed binary contact sensing on palm and fingers reorients novel objects on hardware. Reorienting a die with a learned tactile dynamics model \cite{tian} is a separate task/comparator, not a head-to-head result. In non-prehensile pushing, the table or fixture supplies support; the model must explain motion and mode changes at these external contacts rather than predict grasp retention. Good current-pose and shear feedback can already steer such contact \cite{lloyd2024}.

\subsection{From hidden object properties to contact strategy}
\label{sec:properties}
Consider three closed boxes with the same outer geometry: one light and rigid, one heavy and rigid, and one with a wall that buckles at a low load. A rigid box with mobile contents adds an evolving center of mass. These cases illustrate mechanical ambiguities rather than results from a common benchmark. A geometric estimate can identify reachable contact patches, but does not determine the limiting force or internal load distribution. Images during interaction can reveal deformation or object acceleration; touch can reveal local contact onset, load and slip, including where the contact is occluded. The contribution of either modality depends on the action that generated the observation.

A low-force pad indentation with measured displacement can reveal \emph{effective} compliance. Without calibration it combines the sensor skin, local object geometry, gripper compliance and support motion. Repeating within a safe range at different rates or contact sites can help separate these effects, but does not guarantee identification of a material constant. Dutta et al.~\cite{softpalp} vary palpation and sensing compliance on controlled soft samples to study this dependence; that experiment concerns perception, not downstream closed-loop prevention. A partially supported lift or tilt, with measured reactions and known support conditions, is more informative about apparent weight and load imbalance. A shift in the load during a gentle rotation can reveal that a fixed center-of-mass model is inadequate, without uniquely identifying the contents.

For a simple horizontal push at steady sliding speed, with Coulomb friction and a known horizontal support, the tangential resisting force is approximately $\mu mg$. A single steady measurement cannot separately identify $m$ and $\mu$. Time-varying push profiles allow the inertial term to enter; repeated off-center contacts and tracked rotation add information about the distribution and location of support. The parameters may still be confounded by unknown contact geometry or distributed friction. In an articulated object a weak diagnostic push can reveal motion along a hinge or slider axis, but a small response alone does not distinguish a latch, a hard stop, high friction or unfavorable leverage. Trying a different safe direction or lever arm is more informative than increasing force at the same point. Predictive visuo-tactile interactive perception \cite{dutta} supplies an example of equipment-specific active probing and a measured benefit of using inferred parameters in the same pushing controller.

\begin{table*}[!t]
\caption{From contact observations to control decisions: illustrative regimes, not reported comparative outcomes}
\label{tab:properties}
\centering\footnotesize
\begin{tabularx}{\textwidth}{@{}p{.17\textwidth}YYY@{}}
\toprule
Regime and unknown & Informative observation & Predicted consequence and candidate choice & Physical endpoint and attribution check \\
\midrule
In-hand grasp; incipient slip, limited wall stiffness & Contact load, slip cues and local motion under small changes of grip & Compare increasing force, relocating a finger, or shifting load to the palm; avoid tightening if wall deformation is likely & Retention, slip distance, independently measured deformation and time to recover; compare against force-limited tactile feedback \\
Non-prehensile push; support friction, inertia or articulation & Applied force and observed translation/rotation from more than one low-risk probe & A second direction or contact site may distinguish sliding from hinging or support a lower-load move & Terminal pose, unintended contact loss and peak force; same probes and same live estimates if isolating forecast use \\
Whole-body carry; weight, moving load, fragile surfaces & Skin pressure on plausible load paths, calibrated force and body configuration during supported load transfer & Compare arm--chest bracing, bringing support underneath or setting down; account for balance and redistribution of pressure & Retention, local deformation/damage and balance resources; fixed stance planner and skin feedback for matched comparison \\
Transparent surface; uncertain edge/pose & RGB-D completion or multiview clues plus contact onset and local geometry from touch & Adjust approach angle if the observed surface disagrees; do not infer weight or stiffness from transparency & Pose and first-contact error separately from task success; compare vision with and without contact updates \\
\bottomrule
\end{tabularx}
\end{table*}

ClearGrasp \cite{cleargrasp} illustrates why transparency should not be listed as a property that touch uniquely identifies: learned RGB-D reconstruction can recover useful geometry even when conventional depth measurements are unreliable. The role of touch is to confirm or correct a local contact hypothesis and provide signals for control after contact. In contrast, the whole-body box case has a load-path problem: Armleder et al.~\cite{armleder} held a box between the forearms and shifted it laterally by approximately 10 cm with a 6 N skin-feedback reference. Wrist force/torque sensors do not span that forearm load path. The palm and forearm runs did not use matched protocols, and the result supports distributed sensing and feedback, not a forecast gain.

\subsection{Interpretation rule}
An execution setting with current history $h_t$, candidate action $u$ and predicted future touch $\widehat{z}_{t+1:t+H}$ may score the candidate directly by $q(h_t,u)$ or by applying a score to $\widehat{z}$. The first can implicitly represent consequences while not explicitly forecasting future touch. Replacing the explicit pathway with the direct scorer answers a different question from removing current touch or replacing the whole policy. Even a well-controlled pathway comparison tests the implemented model and its chosen baseline. It does not show generalization to controllers, sensors, delays or embodiments not examined. This distinction defines the F and C rows in Table~\ref{tab:hardware}.

\section{Comparative Evidence from Robotic Manipulation}
\subsection{Distribution and specificity of experimental interventions}
The evidence tables record 36 contrast groups across 27 primary studies. On hardware, eight F groups from seven preprints change access to predicted information, its effective horizon, or its role in the objective; two rows are from one ForeTac system. One E group varies advance event warning. Six S groups vary sensed or inferred current inputs or their representation; seven C groups compare complete controllers, one M group tests parameterization, two O groups test use of imagined data before deployment, and one T group tests source-demonstration augmentation. Some hardware conditions recur. Counts describe the studies selected here and do not estimate the prevalence or reproducibility of results in the field.

\begin{table}[!t]
\centering
\setlength{\tabcolsep}{3.5pt}
\small
\begin{tabular}{@{}lrrr@{}}
 & Physical & Recorded/offline & Sim.\\
\midrule
Live touch / representation & 6 & 0 & 0\\
Predictive validity & 0 & 4 & 0\\
Forecast pathway & 8 & 0 & 1\\
Event-warning horizon & 1 & 0 & 0\\
Whole controller & 7 & 0 & 1\\
State parameterization & 1 & 0 & 0\\
Model use before deployment & 2 & 1 & 0\\
Transfer & 1 & 2 & 1\\
\midrule
Total & 26 & 7 & 3
\end{tabular}
\caption{Coverage of the selected contrast groups, separated by the outcome setting. A zero is a gap in this selected ledger, not proof that no such study exists.}
\label{fig:coverage}
\end{table}

\begin{table*}[!t]
\caption{Selected experiment groups with physical outcomes. Each row represents a contrast group, not a pooled estimate. Codes are defined in Table~\ref{tab:codes}.}
\label{tab:hardware}
\centering\footnotesize
\begin{tabularx}{\textwidth}{@{}>{\raggedright\arraybackslash}p{.085\textwidth}>{\raggedright\arraybackslash}p{.135\textwidth}YYY@{}}
\toprule
ID & Locator & Comparator changes & Reported observation & Interpretation boundary \\
\midrule
C1 (S) \cite{contactworld} & Sec. V-B and Sec. V-D & Vision/tactile representations within a fixed predictive-planning design & Panda: 31.7/45.0/55.8\% across 4 tasks; reBot: mixed effects across 2 tasks & Repeated representations share initial-goal conditions; no prediction-off or source-to-target transfer test \\
\addlinespace[2pt]
C2 (S) \cite{contactwam} & Sec. 4.2, Fig. 4 & Live touch removed at inference from the same checkpoint & USB 27/30 vs 9/30; Ethernet 24/30 vs 8/30 & Tactile modality effect within system, not forecast benefit \\
\addlinespace[2pt]
C3 (S) \cite{touchwam} & Sec. 6.3 & Live tactile input availability & 39/80 vs 30/80 physical task completions & No online forecast toggle; disturbance gate results are simulation \\
\addlinespace[2pt]
C6 (F) \cite{tacpac} & Sec. 4.3 & Corrector sees predicted-touch cache vs cache masked; current touch and forecast-informed plan retained & Mean task success 64\% vs 47\%, five tasks, 20 per condition/task & Tests marginal cache use; forecast still upstream; compute measures not mechanical latency \\
\addlinespace[2pt]
C7 (F) \cite{foretac} & Sec. IV-C, after Table II & Explicit future tactile rollout vs direct candidate-action scorer with current touch and same guidance schedule & 71.3\% vs 60.0\% task; 66.3\% vs 51.3\% task-plus-contact & Four tasks, 20 per method/task; modules and computation not fully matched \\
\addlinespace[2pt]
C8 (F) \cite{foretac} & Sec. IV-D, Table V & Expose 16 vs 1 predicted steps to the same contact scorer & Board wiping 85\% vs 60\% task; 80\% vs 50\% joint & Single task; prefix-averaged error uses different time indices \\
\addlinespace[2pt]
C9 (F) \cite{dextac} & Sec. 4.2, Table II; App. A.7 & Forecasted tactile latents vs direct conditioning with same observations and feature encoder & 74.7 vs 26.6 on four-task score scale & Use task scores, not binary success or inference-only toggle \\
\addlinespace[2pt]
C10 (C) \cite{letac} & Sec. V, Table V & Learned MPC vs tactile PD and analytical MPC & Shake retention 8/10 vs 10/10 for each conventional controller; collision retention 10/10 each & Same sensor but encoding and controller both change; learned method uses less force \\
\addlinespace[2pt]
C11 (C) \cite{tian} & Sec. V, Table I & Deep tactile MPC vs tuned centroid servo & Desired die face 26/30 vs 14/30 & Representation and planning both change; not a forecast-only intervention \\
\addlinespace[2pt]
C12 (M) \cite{dutta} & Sec. IV-B5, Fig. 16 & Same learned iCEM controller with estimated physical parameters vs without & Lower terminal pose error with estimation; eight objects, three runs per condition/object & Forecasting present in both conditions; tests parameters not predictor usage \\
\addlinespace[2pt]
C14 (O) \cite{vitac} & v3 Sec. IV-B & Policy trained with expert data only vs expert plus selected synthetic data & Visual/tactile policy 43.0\% vs 79.5\% after two rounds & 50 trials per method/task/stage; changes data budget, not runtime forecasting \\
\addlinespace[2pt]
C15 (O) \cite{physcanvas} & Sec. 4.5 & Original supervised policy vs world-model post-training & Mean real-robot success 59.1\% vs 70.8\% & Offline policy improvement; no inference-time forecast comparison \\
\addlinespace[2pt]
C19 (C) \cite{tactic} & Sec. VI & Hybrid contact planning vs imitation, with expert reference & Rollover 12/20 vs 3/20; limb repositioning 14/20 vs 5/20, TACTIC vs imitation & Simulation model ablations do not identify runtime forecast benefit on hardware \\
\addlinespace[2pt]
C20 (S) \cite{vtwm} & Sec. 4.2, Fig. 7 & Vision-only vs visuotactile predictive models under a shared visual planning objective & Equal on button reach and reported gains on contact-rich tasks & Open-loop execution of imagined plans; no online tactile-feedback comparison \\
\addlinespace[2pt]
C21 (F) \cite{feelworld} & Sec. IV-D, Table IV & Contact-gated predictive planning objective vs always-on visuotactile objective & Chip 82.5\% vs 47.5\%; fruit 87.5\% vs 75.0\%; USB 75.0\% vs 50.0\% & 40 hardware trials per task reported; tests forecast usage and gating, not forecast versus feedback \\
\bottomrule
\end{tabularx}
\end{table*}

\subsection{Live touch and tactile representation}
Contact-WAM's same-checkpoint test changes the live tactile input while preserving prompts, weights and control stack \cite{contactwam}. Fully seated plugs increased in both USB and Ethernet conditions. However, the change does not turn off the predictive pathway. Conditioning on rim contact after the policy has already acted does not create balanced groups; compare all trial outcomes for the main modality result. Moreover, eventual seating following contact is different from avoiding initial contact or avoiding material damage.

ContactWorld varies representation inside a shared model and planning design across physical tasks and sensor setups \cite{contactworld}. On the Panda, the four-task mean success rate rises from 31.7\% with point clouds alone to 45.0\% with tactile RGB and 55.8\% with a structured tactile field. On the reBot peg task, however, adding the array to point clouds gives 17/30 successes versus 18/30 with point clouds alone; adding the structured field instead gives 24/30. The availability of touch does not guarantee a gain. The comparison tests representations inside the planning design, not whether it beats feedback with equal information. This study also illustrates why a hardware trial count is not a count of independent physical tasks: methods reuse the same initial--goal conditions. TouchWAM's live input masking likewise shows a tactile contribution to the tested policy; removing the input does not establish added value of its future-touch prediction. Its controlled reflex disturbance timing is simulated \cite{touchwam}. Conversely, SPOTS evaluates models on recorded pushing; tactile-enabled forecasts are more useful in some visually ambiguous cases while visually evident motion gives little separation \cite{spots}. That is a prediction result under a particular distribution, not improved contact control.

Higuera and colleagues transferred CEM-selected plans to a robot and executed them open loop \cite{vtwm}. Because both models plan in imagination using a visual goal cost, the comparison isolates a useful design question about using tactile data in the prediction model. It does not show that live touch improved control during execution. The distinction matters in industrial applications where the first manipulation action can shift a part, changing the observation that the next action needs. A plan transferred to the original physical system also does not by itself establish transfer to another embodiment.

\subsection{Explicit forecasts versus adjacent alternatives}
ForeTac tests several questions within one system \cite{foretac}. The most informative hardware control for the expressivity question uses current touch, proprioception and candidate actions, trained with the same good/bad labels and evaluated with the same guidance schedule. The direct scorer can condition on the intended action but has no explicit future tactile rollout. Across four tasks, the explicit model improves reported task success from 60.0\% to 71.3\%, and task-plus-contact success from 51.3\% to 66.3\%. Model training and compute are not fully matched. The joint success criterion incorporates preset tactile thresholds; it does not establish independent damage reduction, even on the fragile-handling task.

A second ForeTac contrast exposes a shorter prefix from the same fitted predictor to the same contact scorer. Board wiping improved from 60\% to 85\% task completion when the visible forecast extended from one to sixteen steps. This is intervention on usable future information for one task, not proof that sixteen steps is the best horizon elsewhere. The prediction errors are averaged over different prefixes; comparing such averages does not disentangle error growth at fixed times from the expected difficulty of more distant predictions. The study also removes candidate actions during offline validation, an informative input-use test, but testing action masks against the same recorded future does not verify physical outcomes under actions never executed in that state.

TacPAC narrows the intervention in another way \cite{tacpac}. The corrector can use live touch and still receive the prediction-informed plan in both groups. Masking the predicted-touch cache lowers mean task success from 64\% to 47\%. This supports the value of giving the corrector access to the cache in that system, above and beyond the action plan itself. This isolates access to one cache more locally than comparing complete controllers. It cannot be interpreted as the total effect of all forecasts, since the planner still uses them. In another variant both the tactile input and its prediction target are removed from the planner, though current touch remains available to the reactive corrector. The latter is a valuable deployment comparison but changes multiple paths, so the two gains should not be added as independent estimates. Its 30.4-ms tactile-expert pass (Table~II in the source) measures computation, not touch-to-mechanical response. The execution traces characterize whether a control step passed during the call, not when contact force changed. DexTacWAM's contrast instead routes the same encoded tactile observations either through predicted latents or directly to the action expert \cite{dextac}. Its four-task ablation shows a substantial score difference, but is a predictive-architecture comparison with a learned control policy. The score is not a success percentage and the intervention is not an inference-only toggle. These three styles of experiment give different leverage: access to a cache conditional on a prediction-informed plan, an explicit forecast versus a direct scorer, and a trained predictive pathway versus tactile conditioning.

FeelWorld adds a comparison that changes \emph{when} to use a future-contact objective, rather than testing whether all forecasting should be removed \cite{feelworld}. A contact-gated planning cost outperformed the cost that applies tactile and visual goals throughout the horizon on all three reported hardware tasks. On chip grasping, the two rates were 82.5\% and 47.5\%. The effect is relevant when a task alternates between free motion and contact, but the always-on baseline still predicts future touch. The paper's separate frame-level slip results illustrate another distinction: an F1 score of 83.4\% for rare slip-positive frames is predictive evidence; it does not yield the number of slips prevented. This distinction holds even when the predicted slip readout is physically interpretable.

HapticWAM tests deployment-time dependence on generated contact using one student checkpoint \cite{hapticwam}. In the reported Table~IV, placement was 21/30 with the intact student and 4/30 when its generated contact frames were clamped to zero, on the first ten matched starts per task. The student takes no live fingertip observations as policy input; the shared execution controller retains tactile safeguards. The official release exposes the intact subset of Table~II but not the 30 intervention logs \cite{hapticrelease}. Thus the second count is an author-reported result, not a fully reproducible public comparison. Clamping can put the trained downstream policy outside its usual inputs; it does not compare the full method with a separately tuned reactive controller or quantify whether imagined contacts are correct. The offline probe measures action-endpoint error. The released score files report 124 four-task validation episodes, whereas v1 states 94. The discrepancy remains unresolved; neither denominator is used to infer contact forecast accuracy.

TouchWorld v2 removes a predicted visual--tactile subgoal while conditioning on current observation and subtask (Sec.~4.4, Fig.~5) \cite{touchworld}. This separates the goal interface from the authors' tests of removing tactile observations or dropping residual correction. The hardware result supports the subgoal interface in that architecture; both visual and tactile future cues are removed together, and the report does not establish a matched training/latency comparison with a tuned reactive alternative. Its subgoal-match evaluation against persistence is a separate offline endpoint. The row is qualitative because comparable ablation denominators and paired trial outcomes are not specified with Fig.~5.

\input{forecast_controls.tex}
TouchCompass v1 provides a retrained alternative with observed touch retained \cite{touchcompass}. The authors remove the future-touch output and loss and its downstream inputs, and retrain the affected modules (Appendix~D.1, Table~10). The four-task mean of 70.50 versus 34.25 combines binary and progress-based scores; for the binary gear assembly task the rate was 85\% versus 30\% (17/20 versus 6/20). This is a more informative assessment of changing the trained pathway than zeroing one input of a fixed policy, but it does not establish a separately optimized reactive comparator with the same response budget. Masking observed touch in the full model is a separate contrast and is not another forecast-off result. The reported residual and command rates do not establish when physical force or motion changes.

\subsection{Complete controller comparisons and mixed results}
Tian and colleagues compare tactile MPC using learned future observations to a hand-engineered, tuned tactile centroid servo \cite{tian}. The learned approach reached the desired die face in 26 of 30 trials against 14 of 30 for the centroid approach, with reduced final pressure-centroid errors for the ball and analog stick. The baseline uses the same tactile modality, but it does not use the same features or decision rule. A centroid can be meaningful for a single contiguous pressure image and much less informative across die-face changes. This makes the complete comparison useful for historically grounding the field while preventing attribution of the full difference to forecasting alone.

LeTac-MPC demonstrates why success, retention and contact intensity should not be treated as interchangeable \cite{letac}. The learned controller retained objects in eight of ten shaking trials; conventional tactile PD and analytical MPC both retained ten of ten. The learned method used less force. In the collision experiment the three feedback methods each retained ten of ten, so the endpoint does not distinguish them under that disturbance protocol. The article also documents damage in a peeled-egg trial. It is not possible to turn the retention and force outcomes into a single superiority statement without defining an application-specific cost for force, damage and drops.

Manipulation with non-fingertip sensors is a materially different operating regime. TACTIC uses distributed arm touch and a hybrid predictive planner; the hardware section compares the deployed system with imitation and provides an expert reference \cite{tactic}. The comparison supports a system-level assessment on the tested maze and manikin tasks (e.g., 12/20 versus 3/20 rollover successes against the imitation controller, compared with 20/20 for expert teleoperation), not attribution of the hardware result to the learned future-contact component that the authors also investigate in simulation. In planar pushing, Dutta and colleagues compare the same learned process model in goal-directed MPC with and without estimates of physical parameters \cite{dutta}. Lower terminal pose error supports using inferred parameters in that controller. It does not show that the predictive controller beats another established pushing method or that parameters transfer across grippers.

\begin{table*}[!t]
\caption{Selected non-hardware outcome groups. Recorded data can originate on hardware without constituting a deployed comparison.}
\label{tab:other}
\centering\footnotesize
\begin{tabularx}{\textwidth}{@{}>{\raggedright\arraybackslash}p{.085\textwidth}>{\raggedright\arraybackslash}p{.135\textwidth}YYY@{}}
\toprule
ID & Locator & Comparator changes & Reported observation & Interpretation boundary \\
\midrule
C4 (P) \cite{foretac} & Sec. IV-D, Table IV & Candidate actions aligned vs masked; observed history unchanged & Marker error 0.2832 vs 0.5209 px & 20,055 windows from 23 episodes; not independent trials or interventional validation \\
\addlinespace[2pt]
C5 (P) \cite{dextac} & Sec. 4.2, App. A.10 & Predict tactile latents vs copy forward & Reported prediction error 0.561 times persistence & Neither offline accuracy nor persistence itself is a hardware control outcome \\
\addlinespace[2pt]
C13 (O) \cite{vitac} & v3 Sec. IV-C & Rank existing policies by imagined success vs real execution & 12 task/checkpoint cells, Spearman 0.790, 12.33 percentage-point mean absolute error & 600 paired initializations do not make 600 ranking units \\
\addlinespace[2pt]
C16 (T) \cite{touchwam} & Sec. 6.7 & Frozen contact-location readout on recorded unseen taxel clips & 30 clips/4,800 frames; correlations 0.87--0.98 by scaling & Encoded sensor layout; transfer of contact readout, not physical property inference or control \\
\addlinespace[2pt]
C17 (T) \cite{touchwam} & Sec. 6.5 & Unified vs native-format training with target demonstrations & 42.5\% vs 22.0\% with 20 demonstrations & Unseen hands with seen arms; simulated task adaptation, not zero shot \\
\addlinespace[2pt]
C18 (P) \cite{spots} & Secs. 5--6 & Tactile-enabled vs vision-only predictive models on recorded pushes & Little separation on visually unambiguous objects; more useful in selected ambiguous longer rollouts & Representation and predictor differ; these examples do not demonstrate hardware control gains \\
\addlinespace[2pt]
C22 (P) \cite{feelworld} & Sec. IV-C, Table III & Predicted contact and slip versus recorded labels & Slip F1 83.4\% at 0.93\% prevalence & 6 fps; frame-level predictive result is not intervention or damage prevention \\
\addlinespace[2pt]
C23 (T) \cite{dextouch} & Sec. IV-C, Table I & Fixed five-hour robot training set with vs without 100 hours of human data & Contact-F1 on held-out robot recordings 0.71 vs 0.55 & Sensing layout aligned and robot training retained; total data differ; no physical control endpoint \\
\addlinespace[2pt]
C27 (F) \cite{mav2} & Sec. V-A, Tables I--II & Model-assisted force feedback vs its shared reactive base & Pooled joint 68.9\% vs 65.0\%; strict lift 81.1\% vs 97.5\% & Paired joint interval spans zero; ID advantage occurs during shared lowering \\
\addlinespace[2pt]
C28 (C) \cite{mav2} & Sec. V-A, Tables I--II & Visuo-tactile imagination RL vs reactive IQL & Pooled force-budgeted lift 11.9\% vs 25.0\% & Method families differ; no attribution to forecasting or physical-robot transfer \\
\bottomrule
\end{tabularx}
\end{table*}

In non-prehensile pushing, Yang et al.~\cite{yangpushing} show that a model-free tactile-pose policy can take a shorter route under several physical disturbances, while the model-based method can avoid less controllable trajectories for nearby difficult targets. The latter uses substantially fewer simulation samples, so this is not a matched-training ablation. The control implication is that a planner can help in some contact regimes without making the reactive or learned direct-policy alternative uniformly weaker.

\subsection{Historical control baselines and boundary cases}
\begin{table*}[!t]
\caption{Additional hardware contrasts. These do not all test action-conditioned rollouts.}
\label{tab:extension}
\centering\footnotesize
\begin{tabularx}{\textwidth}{@{}>{\raggedright\arraybackslash}p{.085\textwidth}>{\raggedright\arraybackslash}p{.135\textwidth}YYY@{}}
\toprule
ID & Locator & Comparator changes & Reported observation & Interpretation boundary \\
\midrule
C24 (E) \cite{veigaearly} & Secs. 3.6, 4.4--4.5; Figs. 11, 13 & Label horizon varied within a BioTac classifier and shared grip rule & Learned classifiers stabilize more grasps at longer windows; spectral comparator largely flat; 70 per setting & Advance event warning; no action-conditioned rollout; horizon reported in steps \\
\addlinespace[2pt]
C25 (C) \cite{shiraiclose} & Sec. V-D, Table II & Analytic tactile MPC vs open-loop contact-constrained plan & 10 and 15 degrees initial tool offset: each 5/5 vs 0/5; 5 degrees: 5/5 vs 4/5 & Tactile state and online replanning both change; no same-sensor reactive comparator \\
\addlinespace[2pt]
C26 (S) \cite{predtac} & Sec. V-C, Table III & Inferred current touch vs measured touch vs visual ACT & 70.0\%, 72.2\%, 21.1\% mean over three tasks; 30 trials per task/condition & Different trained policies; not equivalent by test; infers current touch, not future rollouts \\
\addlinespace[2pt]
C29 (S) \cite{murookatact} & Sec. VI-B, Table I & Separately trained TACT variants with and without tactile/proximity input (same 27 demonstrations) & Paper box held without drop or crushing: 10/14 vs 6/14; smallest size 0/3 for both & Matched placements; 3/3 each large and 0/3 each small; chest examples separate; no contact forecast intervention \\
\addlinespace[2pt]
C30 (C) \cite{wtumi} & Secs. 5.3, 8.6; Tables 3--4 & Enable tactile admittance tracking while retaining force-supervised policy & ViT-FMT bucket 23/25 vs 20/25; ball and pillow each 25/25 either way & Varies the feedback layer, not force forecasting; effect differs by backbone \\
\addlinespace[2pt]
C31 (T) \cite{wtumi} & Sec. 5.2, Table 2 & Add corrected human demos to robot teleoperation data & Bucket 20/25 vs 15/25; ball and pillow unchanged at 25/25 & More total data and target-pose correction; target teleoperation remains; no zero-shot transfer \\
\addlinespace[2pt]
C32 (C) \cite{yangpushing} & Sec. IV-C, Figs. 6--8 & Model-free tactile-pose policy vs model-based tactile-pose planning & Shorter model-free paths in several disturbed cases; more stable model-based trajectories for difficult near targets & Different training and control; no forecast-only change or identification of physical parameters \\
\addlinespace[2pt]
C33 (F) \cite{hapticwam} & v1 Sec. IV-F, Table IV; release Secs. 5, 9 & Intact student vs zero-clamped generated contact at same checkpoint; shared safeguards & Placement 21/30 vs 4/30; ten matched starts per task & Intact arm public; intervention trials withheld; no tuned live-feedback comparator \\
\addlinespace[2pt]
C34 (F) \cite{touchworld} & v2 Sec. 4.4, Fig. 5 & Remove predicted visual-tactile goals; retain current observation and subtask conditioning & Lower six-task success in reported ablation; clean and human-perturbed shown & Visual and tactile futures changed together; no raw paired trial matrix \\
\addlinespace[2pt]
C35 (F) \cite{touchcompass} & v1 App. D.1 Table 10; App. C.1 & Remove future-touch output/loss and inputs to correction/modulation; retrain affected modules; observed touch retained & Mixed score 70.50 vs 34.25; binary gear assembly 17/20 vs 6/20 & Retrained pathway comparison; not a fixed-weight toggle or separately tuned live-only controller \\
\addlinespace[2pt]
C36 (C) \cite{proactiveslip} & Fig. 3, trajectory modulation experiment & Action-conditioned magnetic tactile prediction and MPC vs unmodulated reference trajectory & Smaller reported object rotations over three velocity profiles; five repetitions per test case & Open-loop comparator; prediction and control change together; no matched reactive comparator \\
\bottomrule
\end{tabularx}
\end{table*}

The physical contrasts in Table~\ref{tab:extension} illustrate different roles of tactile measurements and anticipated contact. First, Veiga et al.~\cite{veigaearly} varied the training label horizon while using the same BioTac sensing and the same normal-motion correction rule. Their fixed-plane experiment used 70 trials per feature/horizon setting, covering seven objects. The learned classifiers generally stabilized more grasps with longer warning, although the longer-horizon predictions were harder to classify offline; a spectral detector was largely insensitive to the horizon. We retain the reported step units because the manuscript's conversions to time are inconsistent with its stated sampling rate. This is physical evidence that event timing can matter without a sequential world model. It does not evaluate how a slip forecast changes if the proposed grip adjustment itself changes.

An archival example of explicitly action-conditioned slip prevention is the study by Nazari et al.~\cite{proactiveslip}. Magnetic tactile arrays provide the observations for a forward model conditioned on planned robot motion, and the controller modulates the reference trajectory according to predicted slip. Figure~3 compares proactive trajectory modulation with the unmodified reference under three reference velocity profiles; the authors report five repetitions per test case and reduced object rotation with proactive control. This is a more direct physical use of candidate-action prediction than event warning alone. The comparison, however, jointly changes the availability of closed-loop trajectory modulation and the use of predicted slip, with an open-loop unmodulated reference as its baseline. It is consequently classified as a controller contrast (C36), not as an isolated effect of forecasting over a tuned live-tactile alternative. The authors' earlier magnetic tactile prediction benchmark \cite{mandilactp} provides related offline evidence but is not counted in the ledger as a second hardware control demonstration.

Second, an analytic controller can exploit touch without training a learned world model. In Shirai et al.~\cite{shiraiclose}, GelSlim feedback estimates the state for a contact-constrained MPC in a box-pivoting task. The hardware comparison shows resilience to significant perturbations relative to an open-loop planned trajectory, but changes both the online observations and the control policy. Its 2-Hz MPC rate describes that implementation, not a demonstrated minimum rate for pivots or quick slip response. A well-tuned current-state comparator is a stronger next control than another open-loop trace.

Third, an inferred tactile signal need not be a future signal. Fan and Guo~\cite{predtac} estimate current tactile maps from past and present vision and proprioception. Separately trained ACT policies achieved 70.0\% mean success with inferred current touch, 72.2\% with measured touch and 21.1\% with vision alone over three hardware tasks. The comparison neither establishes equivalence nor isolates future-contact dynamics. It is particularly useful as an alternative explanation when a new predicted-touch interface is compared only with vision.

Two older feedback systems clarify the range of credible baselines. Kaboli et al.~\cite{kaboli2016} used local three-axis contact-force sensing to detect/correct slip and adapt grasp force for deformable objects with shifting mass. Here the OptoForce transducer is optical in principle but produces force channels rather than camera images of the contact. Lloyd and Lepora~\cite{lloyd2024} used images from a tactile skin to estimate contemporaneous contact pose and shear, with Bayesian state filtering and PID feedback for surface following and pushing. Spatial estimates can improve what a controller knows now without supplying a forecast of the effects of alternate future moves. These are exemplars for selecting task-appropriate comparators, not head-to-head matches for the recent systems.

\subsection{Whole-body grasping and manipulation}
An enveloping humanoid grasp can distribute load over palms, forearms, upper arms and chest. Several contacts can maintain retention with lower local pressure, but may also redistribute load in ways a single fingertip reading cannot resolve. Whole-body manipulation adds changes in support as the object is reoriented, carried or braced; in a walking humanoid the feasibility of the next manipulation action also depends on balance and available stance. The sensor coverage in a demonstrated task should be stated rather than assumed: the papers below instrument selected links, not every surface of the robot.

Armleder et al.~\cite{armleder} held a deformable ball between hands, arms and torso and regulated contact using measured skin feedback. This is a hardware example of distributed prehensile support without a learned rollout. Murooka et al.~\cite{murookatact} instrumented the chest, upper arms, forearms and wrists of RHP7 Kaleido. The compared input variants were trained from the same 27 demonstrations and run at matched placements (Sec.~VI-B); this is not an inference-only sensor toggle. Full versus no tactile/proximity input yielded 10/14 versus 6/14 distortion-free box holds: 3/3 versus 1/3 on medium, 4/5 versus 2/5 on unseen, tied at 3/3 on large and 0/3 on small. The bag/chest demonstrations are separate feasibility tests. Predicting an action sequence is not in itself predicting the resulting contact state.

WT-UMI \cite{wtumi} predicts a reference force trajectory along with robot pose chunks and uses tactile admittance to track it on a humanoid. For the ViT-FMT backbone, switching on admittance improved bucket success from 20 to 23 of 25, while yoga ball and pillow results stayed at 25 of 25. Another backbone's bucket success fell from 21 to 19 of 25 with admittance. The tested intervention varies feedback, not the predicted reference alone. Adding corrected human demonstrations to a robot-teleoperation set separately improved bucket success from 15 to 20 of 25; more total data and target-pose correction prevent attribution to zero-shot cross-embodiment transfer. These are concrete whole-body results, but neither estimates what the predicted reference adds relative to the same live controller. Table~\ref{tab:scaleaudit} links each contact scale to the strongest evaluated step and the untested next comparison.

A fair next comparison would hold distributed skin, reachability, balance control and local force limits fixed, then substitute a well-tuned live-feedback reference for the model's predicted reference. A stronger candidate-rollout test would start from matched object poses and contact configurations and compare, for example, regrasping with a forearm against maintaining a chest brace. Report object retention and pose, local pressure or independently observed damage, and balance or discrete changes of support separately. Contact centering can improve without higher completion, and neither metric alone proves prevention of a drop.

\input{scale_audit.tex}
\subsection{Offline evaluation and training}
A robot world model can be valuable without running during deployment. ViTacWorld's real--imagined comparison aggregates checkpoints and tasks into twelve ranking cells \cite{vitac}. Its reported Spearman coefficient of 0.790 describes ordering over those cells, not 600 independently verified trial predictions. An average absolute error of 12.33 percentage points is compatible with fair ranking and consequential miscalibration of absolute success. A useful deployment decision should specify whether it only needs a ranking or needs a reliable probability for individual candidates. ViTacWorld separately reports improvements in hardware from adding selected synthetic rollouts during training. This changes the training data budget and supports a model-as-data-generator role, not the value of forecasting during execution.

Physical Canvas similarly uses imagined interaction to post-train a robot policy and reports a physical test of the resulting policy \cite{physcanvas}. The reported 59.1\% to 70.8\% mean success improvement for the tested backbone is valuable evidence for training-time use. It should not be collapsed with the policy-evaluation correlation, which measures agreement of predicted versus physical outcomes across batches. More generally, if a compact policy can benefit from a large model only at training time, applying real-time constraints to the large model would answer the wrong engineering question. A fair comparison instead tracks extra training interactions, synthetic sample selection, access to labels, and evaluation on untouched target conditions.

\subsection{Negative and mixed evidence across endpoints}
The direction of an effect can depend on the constraint and test distribution. Ma's revised lifting study~\cite{mav2} compared a model-assisted candidate selector to its shared reactive force-feedback base in MuJoCo. Across 120 distinct test environments, pooled force-budgeted success was 68.9\% versus 65.0\%, a paired difference of 3.9 points with a 95\% interval spanning zero. Strict lifting, without the force-budget criterion, was 81.1\% versus 97.5\%. The improvement in the in-distribution force-budgeted metric occurred during the shared scripted lowering phase, so it does not demonstrate fewer force violations during active lifting. Independently trained reactive IQL with vision and touch also outperformed the world-model imagination policy on the pooled constrained metric, 25.0\% versus 11.9\%, but that comparison varies the learning regime. Neither finding is hardware evidence. Together with the LeTac-MPC shaking results on hardware, these comparisons make a practical point: changing the contact budget, endpoint definition or difficulty distribution can reverse the preferred method. Separate loading, lifting and release outcomes before attributing an aggregate task effect to anticipation.

\subsection{What transfers}
The TouchWAM study reports evaluation on unseen hands after target demonstrations in simulation, and a separately frozen contact-location readout on recorded data from an unseen taxel format \cite{touchwam}. Transfer of contact location is a positive result in the perception layer, with sensor region and surface coordinates supplied. It is not evidence that target hardware can independently estimate friction or center of mass from its own probes, nor that it can manipulate without target demonstrations. Comparing several sensors with one methodology tests portability of the methodology; transferring learned dynamics from sensor A to B requires a source-to-target intervention, defined calibration access, and a target-only reference. For embodiment claims, state explicitly whether the change is in arm kinematics, end-effector morphology, sensor transduction, placement or object--support interface. Aggregate success across robots cannot substitute for these distinctions.

DexTouch-WM holds the amount of robot training data fixed and adds an aligned human tactile corpus \cite{dextouch}. This adds a stronger domain-transfer contrast on recorded robot episodes, but human and robot hands use an aligned sensing layout. Relative to robot-only training, adding 100 hours of human data increased contact F1 from 0.55 to 0.71. This distinguishes the value of relevant human interactions at a fixed \emph{robot} data budget from equal total-data comparisons. It does not demonstrate control from a new transduction technology or transfer of object property inference. The comparison complements the frozen readout in TouchWAM: one tests added source data for prediction; the other tests whether a perception readout can operate on a different sensing format without head refitting.

\section{Implications for experiments and engineering decisions}
\subsection{Selecting an appropriate predictive interface}
A one-step discriminative score may be sufficient if the action space is small, inexpensive to explore and involves well-supported commands. A richer rollout becomes a distinct candidate when the same immediate sensory state admits actions with substantially different contact sequences, or when the cost of a candidate depends on multiple phases. The relevant comparison is not the size of the model but the structure of the extra decision information. For example, an explicit sequence can help a scorer account for changes in the direction of load, while a direct action score can be cheaper if the same set of histories and actions already covers those effects. Results from ForeTac give a concrete but limited positive comparison; LeTac-MPC gives a reason to include conventional tactile controllers and to present force alongside retention. Good robotic engineering can retain a fast local controller even when a slower planner adds value at another phase.

\subsection{Distinguish the comparison that a design decision needs}
Let $Y$ denote a fixed physical endpoint, $\mathcal S$ the sensing configuration, $\mathcal T$ the training budget and $\mathcal R$ the execution resources. For a particular architecture, define $Y_i(F=1)$ and $Y_i(F=0)$ as potential outcomes for experimental unit $i$ with the specified prediction pathway accessible or disabled. A controlled contrast in the target experimental population is
\begin{equation}
 \Delta_F=\mathbb E_i[Y_i(F=1)-Y_i(F=0)
 \mid\mathcal S,\mathcal T,\mathcal R].
 \label{eq:contrast}
\end{equation}
The intervention must define what is disabled and what remains available; this notation does not establish causal identification in the reviewed studies. Controlling or randomizing initial conditions, preserving action authority and measuring nuisance differences are necessary to interpret estimated effects. For a deterministic mask, one fitted checkpoint provides no estimate of between-training variation, and the masked inputs may lie outside its training distribution. For comparisons of architectures trained separately, the contrast instead includes the learning and adaptation induced by the architecture. A separately tuned alternative, rather than a masked instance of the larger policy, addresses the practical question of design utility. If a method changes computation or timing, compare both methods at a common resource budget where possible and report the unconstrained performance--cost trade-off separately.

The eight F groups can be subdivided by intervention: fixed-model access masking (C6 and C33), explicit rollout versus direct candidate scoring (C7), forecast horizon (C8), learned future-conditioned pathways (C9 and C35), objective gating (C21), and removal of a bundled future visual--tactile goal (C34). These are not repeated realizations of one effect. In particular, changing the predictive goal and changing the availability of an additional sensor affect different causal paths. A single nominal class must not be used to pool such results.

The selected studies also point to a recurrent asymmetry in resource comparisons. Offline models can spend extra compute to estimate policy rank or generate data without paying inference cost at the robot. Online contact guidance has to meet a real sensing-to-actuation budget, but a slower planner can still be useful if it operates outside a separately controlled reflex loop. Reporting planning frequency, sensor age and measured corrective response separately would make results more portable than quoting one throughput number. The same applies to demonstrated transfer: record target calibration, aligned sensor metadata, and the number and duration of target demonstrations as resources, not just as descriptive notes.

\subsection{Separate information gain from command selection}
For the cases in Table~\ref{tab:properties}, compare three systems in the same apparatus: vision and proprioception, those signals plus live tactile sensing with a tuned reactive controller, and the same live tactile estimate plus an action-conditioned forecast. The first contrast tests additional observations in the chosen architecture. The second asks whether the forecast changes the action enough to improve the outcome when current information and admissible actions are matched. Keep the local force-limit controller active and identical in the last two arms, and log whether alternative actions really differ before crediting a result to the forecast. Compare a retrained reactive policy separately from a forecast-mask intervention on the same weights.

Active probing can itself change what a controller knows. Fix the probes and history to test the use of predicted dynamics, or cross shared versus model-selected probing with forecast on versus off to measure both mechanisms. Independently characterize the material or load over a declared operating range and measure physical outcomes with an instrument or blinded assessment separate from the model's training target. If plausible parameter values lead to different safe actions, report how the controller handles that ambiguity: gather a further observation when feasible, switch to a conservative support, or abort. Report these as different outcomes rather than calling every nonfailure a completed manipulation.

\subsection{Resource-normalized evaluation and physical endpoints}
For decisions about deploying a forecast, compare sensing and controller resource budgets, inference latency distributions and physical task outcomes. An offline trajectory error misses model blind spots and does not indicate whether a corrective action is available. Document synchronized times for sensor sampling, model availability, command writeback, and the first measured corrective force or motion, against a task-relevant deadline. Classify each link as measured, reported only as compute or command scheduling, or unmeasured. Use predeclared task completion, measured force and independently assessed damage as separate outcomes. For matched starts, the unit for paired uncertainty is the matched trial or independent experimental block, not a sensor frame; one fitted policy per condition does not give between-training-run uncertainty. Report a paired interval only when the pairing and outcomes are recoverable. Where only aggregate task success is available, retain the original descriptive result. Comparing trials across distinct task stages without recording interventions can misattribute success to early action selection when recovery or repeated attempts do the work. For a transfer decision, characterize data and time spent on target sensors instead of treating all pretraining as free. A reusable ledger can record multiple outcomes from one experiment without claiming they are multiple independent replications.

\subsection{Strength and limits of the comparative evidence}
The eight selected hardware F groups come from seven preprints. They test different interventions, including narrower pathway masking without retraining, prefix length, prediction versus direct scoring, learned interface changes, and use of the already available forecast in an objective. They do not form independent estimates of one forecast effect. In Table~\ref{tab:controls}, no row demonstrates broadly superior task outcomes against a separately tuned live-feedback alternative with sensing, action authority, training and end-to-end response all matched. Among whole-controller comparisons the endpoint can reverse the preference, as grasp retention and force illustrate. No comparison in the selected collection was identified that holds sensing, training and timing equivalent and independently establishes a reduction in object damage attributable to the forecast. This is a limit of the evidence sampled here, not a universal absence claim.

\subsection{Limitations}
The targeted retrieval was not exhaustive. The evidence base includes unpublished preprints whose protocols and results can change; several candidates identified in the December update require full-text comparator verification. The ledger favors inspectable quantitative contrasts and is not suitable for publication-bias estimation; selecting strong comparisons can overrepresent reports with positive results. Coding was done for this review without an independently replicated extraction. Most reports provide aggregate results rather than trial identifiers; heterogeneity and dependence prevent a meaningful pooled effect estimate from these reports. Some figure labels and physical outcome definitions are task-specific and remain in their native units. The evidence also concentrates on a small set of laboratory objects and disturbance conditions, with limited support for production or out-of-distribution claims.

\input{research_agenda}

\section{Conclusion}
The scientific motivation for tactile world modeling is the prediction of how mechanical interaction develops under alternative robot actions. The task is not reducible to tactile image synthesis, contact classification or the construction of a larger multimodal policy. It requires a representation of the interaction that preserves distinctions relevant to the evolution of the object, the feasibility of contact and the consequences of the intended motion. Contact-aware representations, active property inference, data generation and online planning serve complementary purposes; improvement in one of these components does not establish improvement in the others.

The experimental literature examined here suggests that access to predicted contact, appropriately selected forecast horizons and contact-dependent guidance can improve outcomes within particular systems. Nonetheless, the contribution of prediction cannot be separated from sensing, learned representations and controller design in many of the reported comparisons. Grasp retention and force regulation may also favor different controllers under identical disturbances. This is precisely why physical outcomes, rather than predictive accuracy or aggregate success alone, must remain the basis of comparison. The sampled studies do not establish a general advantage of tactile world models over independently optimized live-feedback alternatives under equivalent resources.

I anticipate that the most substantive advances will arise from integrating action-conditioned physical inference with robust local feedback, rather than from replacing feedback with open-loop imagined contact. The appropriate division of responsibility depends on the contact regime: a planner may anticipate a change in support, while a local controller regulates rapidly evolving load and slip. Active interaction should be used to resolve task-relevant mechanical ambiguities; uncertainty outside the supported interaction distribution should constrain the action selection itself.

A tactile world model ultimately earns its place in a manipulation system when it improves a decision that would otherwise be made with incomplete knowledge of the forthcoming interaction. Establishing that improvement requires deliberate physical interventions, comparison with credible feedback alternatives, and independent measurements of retention, accuracy, force, deformation and recovery. Such evidence is the foundation for transferring predictive tactile intelligence from constrained laboratory tasks to more heterogeneous robotic environments.

\section*{Acknowledgment}
AI tools assisted with literature-search support and editorial revision.

\input{references.tex}
\end{document}

%% file: foundations.tex
\section{Physical and Computational Foundations}
\label{sec:foundations}

\subsection{From interactive perception to contact dynamics}
The history of tactile prediction is inseparable from active perception. A change of viewpoint in active vision alters the evidence available about an object \cite{aloimonos}; deliberate mechanical excitation additionally alters forces, deformation, and sometimes the object's configuration \cite{bohg}. Early work on robotic touch organized the evidence obtained at successive levels, from raw signals through contact and object properties to information about actions \cite{litactile}. A representation at one of these levels need not retain the information required at another. For example, an embedding that reliably discriminates textures can be insensitive to absolute load, while a force-regression model may not distinguish surfaces whose friction coefficients differ.

A model of interaction dynamics addresses a different problem from passive recognition. A useful example is mass estimation through pushing: visually identical objects may respond differently to the same applied impulse, and the tactile observation is determined jointly by the object, the excitation and the contacting mechanism. Active dual differentiable filtering \cite{pushtoknow} and predictive cross-modal exploration \cite{predictcross} apply this principle to object parameter inference, while the subsequent study in \cite{dutta} examines the effects of parameter estimation on a model-based controller. These contributions constitute a related research trajectory, not three independent demonstrations of the same control effect. Learning tactile image evolution for receding-horizon servoing \cite{tian} and predicting tactile signals from candidate motion using magnetic arrays \cite{mandilactp} illustrate earlier observation-space models. The more recent work on tactile pretraining and world-action models extends this progression through large-scale representation learning, joint prediction of complementary sensory streams and amortized action generation.

\subsection{A partially observed interaction model}
Let $x_t=(q_t,\dot q_t, s_t,c_t,\vartheta_t)$ denote a physical state comprising robot configuration and velocity, object state, contact mode, and mechanical parameters. The object state $s_t$ can include articulated coordinates or deformation rather than merely rigid pose; $c_t$ describes the active contact set and local stick--slip state. Parameters $\vartheta_t$ may include mass, inertia, friction and effective stiffness. They can evolve, for example when contents move or a compliant object changes shape. The sensor state $d_t$ describes calibration, deformation history, temperature, or other relevant device-specific effects. The issued command $a_t$ is distinguished from the realized physical input $u_t$, which depends on the actuator and low-level controller. An appropriate stochastic factorization is
\begin{align}
 u_t &\sim p(u_t\mid x_t,d_t,a_t),\\
 (x_{t+1},d_{t+1})&\sim p_\theta(x',d'\mid x_t,d_t,u_t),\\
 o_{t+1}&\sim p_\phi(o'\mid x_{t+1},d_{t+1},u_t).
 \label{eq:observation}
\end{align}
Here $o=(o^v,o^\tau,o^p)$ comprises visual, tactile and proprioceptive observations. Equation~\eqref{eq:observation} is a joint likelihood, not an independence assumption about the modalities. For instance, pose calibration and surface deformation can induce correlated errors in visual and tactile estimates. The physical state need not be fully accessible during either training or deployment.

With recorded history $h_t=(o_{0:t},a_{0:t-1},u_{0:t-1})$, let $b_t$ be a posterior over $x_t,d_t$. A commanded action sequence $A$ induces the forecast distribution
\begin{equation}
 p_\theta(x_{t+1:t+H},o_{t+1:t+H}\mid h_t,A),
 \label{eq:rollout}
\end{equation}
obtained by integrating uncertain initial state, realized inputs and sensor states. In a latent implementation, a learned transition $p_\theta(z'\mid z,u)$ and emission model $p_\phi(o'\mid z',u)$ approximate this operation. The latent state must not be interpreted as a calibrated physical variable without independent validation. A learned model conditioned on actions observed during training also does not necessarily predict the outcome of an intervention unsupported by those data. Command diversity, held-out loading paths and controlled variations in mechanical parameters are essential for assessing this limitation.

For manipulation, the central representational requirement is not that the latent state reconstruct every observed tactile feature. It must preserve differences in mechanical state that lead to different admissible actions or outcomes. For instance, two contacts may appear geometrically similar but have different slip margins. Collapsing those states into the same representation can make a learned transition model unsuitable for grasp stabilization, even if it reconstructs the dominant appearance of the tactile signal. This criterion also explains why the amount of tactile data alone is an inadequate measure of the quality of a predictive representation.

Recent cross-modal latent filtering \cite{cmlf} models the evolution of beliefs about physical properties using information from vision and touch. Action-conditioned latent surface perception \cite{tacser} similarly investigates structured physical representations rather than fixed texture categories. These approaches clarify how a latent dynamics model can be physically useful without synthesizing photorealistic tactile imagery. Their perception endpoints should be distinguished from demonstrated changes in the success of a manipulation policy.

\subsection{Operational definitions and prediction interfaces}
The term world model is used here for a model of state or observation evolution that can support anticipating the consequences of robot interaction. A model may predict a sensor field, explicit physical quantities or latent variables. A \emph{foundation model} concerns reusable pretrained representations or capabilities; it is not defined by the presence of a transition model. Conversely, a task-specific world model need not be a foundation model. Joint world-action generators produce actions together with predicted observations, but their use of future supervision differs from a separately callable dynamics model that accepts alternative actions. Table~\ref{tab:interfaces} specifies the operational distinction.

\begin{table*}[!t]
\caption{Predictive interfaces and the corresponding scientific tests. Interfaces can coexist within a single system.}
\label{tab:interfaces}
\centering\footnotesize
\begin{tabularx}{\textwidth}{@{}p{.18\textwidth}YYY@{}}\toprule
Interface & Computational output & Typical use & Minimum informative test \\\midrule
Reactive tactile estimation & Current contact, displacement, force or slip state & Reflex or state feedback & Calibrated current-state error and physical response latency \\
Advance event predictor & Risk of an upcoming slip or loss of contact & Warning before a local feedback response & Matched grip rule at different warning horizons, event timing and false alarms \\
Direct candidate scorer & Expected task or contact cost for a proposed action & Rank candidate grasps or motions & Held-out candidate actions; task outcome compared with a rollout-based scorer \\
Action-conditioned world model & Predicted state or observations over a sequence of actions & Planning, monitoring, data generation & Multi-step forecast under held-out commands and separate decision ablation \\
Joint world-action generator & Actions and future sensory tokens, generated jointly or hierarchically & Policy learning and action-chunk generation & Information-flow audit; separately trained variant without future supervision \\
Pretrained tactile representation & Reusable embedding across data, tasks or sensors & Transfer, state estimation, policy initialization & Target-only baseline; frozen and adapted encoders; independent physical targets \\\bottomrule\end{tabularx}
\end{table*}

A predictive classifier estimating $P(\mathrm{slip}_{t+\Delta}\mid h_t)$ can announce the onset of a disturbance earlier than a reactive detector. It cannot in general answer which of two candidate commands produces less slip unless it conditions on those commands and is validated under them. Similarly, a direct value estimate $Q(h_t,a)$ may be the simplest adequate decision interface even when it contains no explicitly inspectable contact forecast. The strongest comparison of a world model with a direct scorer therefore holds the candidate actions and available history fixed, not merely the robot and object set.

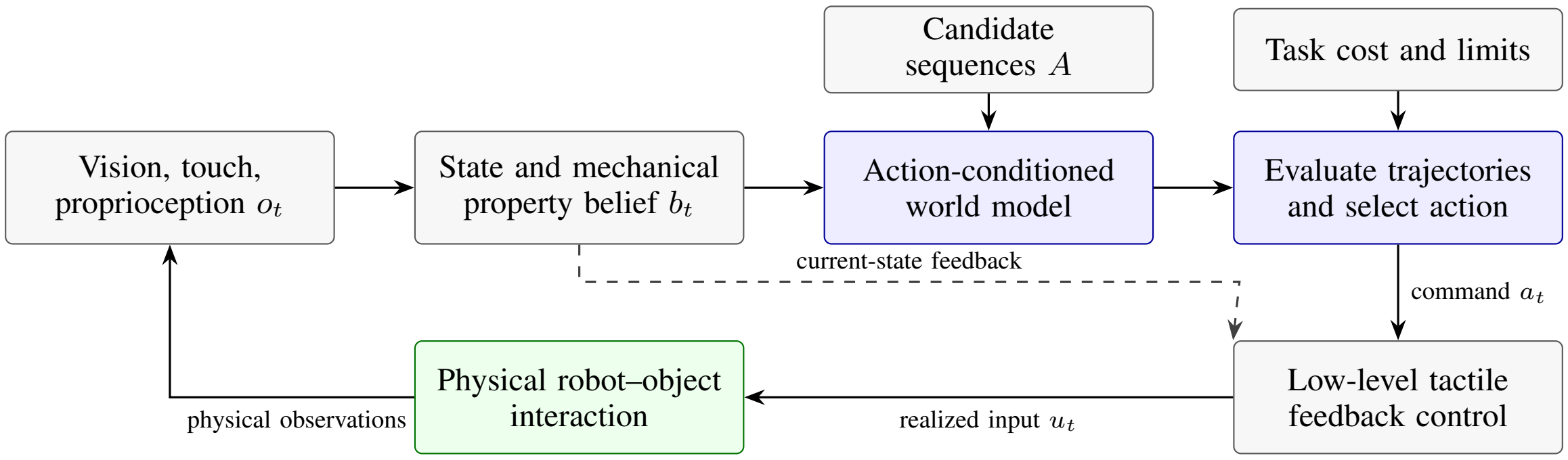
\begin{figure*}[!t]
\centering
\begin{tikzpicture}[
 >=Stealth,
 b/.style={draw=black!65,rounded corners=2pt,align=center,text width=3.0cm,minimum height=11mm,inner sep=3pt,font=\small,fill=black!3},
 pred/.style={b,fill=blue!7,draw=blue!60!black},
 phys/.style={b,fill=green!7,draw=green!45!black},
 arr/.style={->,semithick},
 fb/.style={->,semithick,dashed,draw=black!75},
 every node/.style={font=\small}]
\node[b] (sense) at (0,0) {Vision, touch,\\proprioception $o_t$};
\node[b] (belief) at (4,0) {State and mechanical\\property belief $b_t$};
\node[pred] (model) at (8,0) {Action-conditioned\\world model};
\node[pred] (decision) at (12,0) {Evaluate trajectories\\and select action};
\node[b,minimum height=8mm] (cand) at (8,1.35) {Candidate sequences $A$};
\node[b,minimum height=8mm] (cost) at (12,1.35) {Task cost and limits};
\node[b] (control) at (12,-2.05) {Low-level tactile\\feedback control};
\node[phys] (plant) at (4,-2.05) {Physical robot--object\\interaction};
\draw[arr] (sense)--(belief);
\draw[arr] (belief)--(model);
\draw[arr] (cand)--(model);
\draw[arr] (cost)--(decision);
\draw[arr] (model)--(decision);
\draw[arr] (decision.south)--node[right,font=\scriptsize]{command $a_t$}(control.north);
\draw[arr] (control.west)--node[below,font=\scriptsize]{realized input $u_t$}(plant.east);
\draw[arr] (plant.west)-| node[pos=.24,below,font=\scriptsize]{physical observations} (sense.south);
\draw[fb] (belief.south) -- (4,-.92) -- node[above,font=\scriptsize]{current-state feedback} (10.45,-.92) -- (control.north west);
\end{tikzpicture}
\caption{Functional organization of predictive tactile manipulation. A belief estimated from current observations conditions candidate-action forecasts. Predicted trajectories are evaluated against task costs and physical constraints; the selected command $a_t$ is implemented by a local feedback controller, producing realized physical input $u_t$. The dashed pathway supplies current-state feedback independently of explicit prediction. Solid arrows indicate the predictive decision and physical observation loop. The diagram is a conceptual architecture, not a reported implementation.}
\label{fig:loop}
\end{figure*}

\subsection{Prediction, active identification and control}
The distinction between estimating the state of an object and computing the next action is easiest to see in a contact probe. Let $\vartheta$ be a mechanical parameter vector. For an admissible probe $a$, an identification objective is the expected reduction in uncertainty,
\begin{equation}
 I(\vartheta;o'\mid h_t,a)
 =\mathbb E_{o'\mid h_t,a}
 \left[D_{\mathrm{KL}}\big(p(\vartheta\mid h_t,a,o')\Vert
 p(\vartheta\mid h_t)\big)\right].
\end{equation}
The probe may instead be optimized for downstream task value if reducing uncertainty in every parameter is unnecessarily costly. Surface and pose exploration using information gain \cite{infoactive,vitshape,sharedpose} exemplify this distinction. Geometric evidence is valuable when it changes the choice or location of contact, but accurate shape reconstruction alone does not establish a stable grasp or identify friction.

At the planning level, an action sequence may be selected by
\begin{equation}
 A^*=\arg\min_{A\in\mathcal A}
 \mathbb E_{p_\theta}\left[\sum_{k=0}^{H-1}
 \ell(x_{t+k},a_{t+k})+\ell_H(x_{t+H})\right],
 \label{eq:mpc}
\end{equation}
with state, force and actuator constraints and a stated risk tolerance. A chance constraint on a physical event $g(x,a)>0$ is meaningful only if the corresponding predictive probabilities are calibrated over relevant contact conditions. In a receding-horizon implementation the first command is executed and the belief is updated using actual observations. Figure~\ref{fig:loop} emphasizes that a rapid local controller can regulate the contact independently of the slower prediction cycle.

The appropriate horizon depends on the disturbance and the response dynamics, not solely on the number of frames emitted by a network. If $T_s$ is the acquisition-to-ready delay, $T_p$ the prediction and selection time, and $T_a$ the command-to-measured-response interval, a preventive response to a forecast event must begin before that event. A forecast $\Delta$ seconds ahead provides a useful margin only when $T_s+T_p+T_a<\Delta$ in sustained operation, allowing for timing variability and any required settling time. Predicted event probabilities and threshold crossings should be assessed against synchronized independent measurements rather than the model's own generated contact labels.

\subsection{Decision relevance under prediction uncertainty}
Prediction errors should be evaluated relative to the decision boundary. Let $J(A)$ denote the expected physical cost of an admissible command sequence and $\widehat J(A)$ its model-based estimate. If the error of the cost estimate is bounded by $\epsilon$ over a candidate set, a predicted cost difference greater than $2\epsilon$ between two candidates is sufficient to preserve their true ordering. In the absence of such a margin, a more accurate sensory prediction need not lead to a reliable preference. This elementary ordering argument assumes comparable cost definitions and valid error bounds in the encountered interaction regime; neither assumption follows from reconstruction accuracy. In practice, uncertainty in both the current contact state and the action-conditioned transition should inform whether to proceed, probe further, retain a conservative contact strategy or replan. The critical evaluation is therefore the calibration of decision-relevant errors, including constraint violations at contact transitions, rather than merely the mean error across all predicted sensor samples.

\subsection{Contact mechanics and identifiability}
In a locally smooth observation model $o=g(\vartheta,u)+\epsilon$, with Gaussian noise covariance $R\succ0$, the local sensitivity is $J_u=\partial g/\partial \vartheta$. The information contribution $J_u^{\mathsf T}R^{-1}J_u$ is rank deficient if some parameter perturbations have no measured effect. Stacking observations from dynamically distinct probes can reduce this deficiency. The criterion is local; it does not ensure global identifiability, nor does it apply across discontinuous transitions without an appropriate mode-dependent observation model.

Consider a symmetric two-finger pinch with total gravitational tangential load $mg$. Under an ideal Coulomb approximation the local friction constraints satisfy $\|f_{\mathrm{tan},i}\|\leq \mu_i f_{n,i}$. With equal normal forces $N$, identical $\mu$, centered mass and no extra support, $2\mu N\geq mg$ is a necessary static condition. An unknown friction coefficient and mass are confounded by a threshold observation alone. A calibrated unsupported lift constrains load; controlled relative motion can constrain friction. For compliant objects the pressure distribution and local deformation impose upper as well as lower force limits. If no feasible interval exists, relocating contacts or introducing support is preferable to simply increasing grip force. Earlier studies of moving centers of mass \cite{kaboli2016,yaocom} demonstrate why internal mechanical properties matter even when outer geometry is uninformative. Articulated manipulation \cite{artreg} adds uncertainty about the location and direction of admissible motion; a large resistance can indicate a constraint, friction, a latch or an unfavorable lever arm.

\begin{table*}[!t]
\caption{Physical quantities, informative probes and confounding factors. The listed probes are illustrative and do not guarantee unique identification.}
\label{tab:observability}
\centering\footnotesize
\begin{tabularx}{\textwidth}{@{}p{.15\textwidth}YYY@{}}\toprule
Quantity & Candidate excitation and evidence & Principal ambiguities & Implication for action \\\midrule
Mass, center of mass & Supported-to-unsupported lift; orientation-dependent wrench & External support, unknown acceleration, unequal load sharing & Select support, acceleration and contact geometry \\
Inertia, support friction & Varied pushing acceleration and off-center forces; tracked motion & Contact location, force distribution, coupled translation and rotation & Choose push direction, speed and point of application \\
Friction and slip & Calibrated normal preload and tangential excitation; local relative motion & Adhesion, velocity dependence, nonuniform pressure & Allocate normal force and detect mode transitions \\
Effective stiffness & Force--displacement trajectory under controlled indentation & Sensor compliance, object geometry, support and viscoelasticity & Bound load and deformation, select grip or bracing \\
Articulation & Small multi-directional probes at distinct lever arms; pose tracking & Locked joint, stop, friction and local deformation & Infer feasible direction and avoid excessive constraint force \\
Local geometry & Touch under measured pose and load, combined with visual evidence & Occlusion, registration, skin deflection and load history & Revise local contact hypotheses and approach pose \\\bottomrule\end{tabularx}
\end{table*}

For transparent objects, the comparison between learned visual geometry and active touch is particularly revealing. The ACTOR study \cite{actor} investigates category-level transparent-object reconstruction from active tactile measurements, while visual depth repair \cite{cleargrasp} provides a complementary prior. Neither geometry method by itself resolves the object's inertial parameters or determines an acceptable grasp load. This is the motivation for the separate observability and task endpoints in Table~\ref{tab:observability}.

%% file: sensing_architecture.tex
\section{Sensing, Representation and Model Architectures}
\label{sec:sensingarchitecture}
\subsection{Sensor-specific observations and contact bandwidth}
A tactile world model forecasts the output of a transduction mechanism or a physical variable inferred from it. These are different prediction targets. Optical sensors observe deformation of an interface under illumination; the pixel sampling rate is not the independent spatial resolution of the mechanical field. Recovering forces from visual markers or surface geometry requires calibration, and the same deformation can result from different combinations of normal and tangential load. Other sensor designs exhibit analogous nonuniqueness. Magnetic systems measure changes in field geometry under deformation, capacitive arrays measure changes in capacitance, and resistive elements respond to strain, pressure or conductive-path changes. The device mechanics, packaging and processing influence what is observable and when measurements become available \cite{dahiyasense,kappassov,schmitz}.
 
The choice of architecture should follow the physical information available, not the convenience of formatting all measurements as an image. Table~\ref{tab:sensortypes} relates sensor classes to forecasting targets and the resulting evaluation constraints. Methods based on distributed binary contacts, as in \cite{rotating}, show that meaningful manipulation can be achieved without dense deformation imagery when contact coverage is appropriate. Direct capacitive slip sensing can exploit changes in taxel sampling and signal bandwidth for rapid repositioning and slip correction \cite{gloumakov}. Such a reactive comparator is particularly relevant when the cost of the predictive model is justified primarily by early intervention.

\begin{table*}[!t]
\caption{Transduction and prediction. A physical quantity listed in the second column is recoverable only to the extent allowed by calibration and excitation.}
\label{tab:sensortypes}
\centering\footnotesize
\begin{tabularx}{\textwidth}{@{}p{.17\textwidth}YYY@{}}\toprule
Sensor family & Useful observation or forecast & Important limitations & Implication for model evaluation \\\midrule
Optical deformation imaging & Contact patch geometry, marker motion, shear and distributed deformation & Membrane mechanics, illumination, field of view, image transport & Test force reconstruction against physical reference; characterize acquisition and processing delay \\
Magnetic or capacitive arrays & Multiaxis local load, pressure distribution and slip-related changes & Field coupling, electrode parasitics, temperature, calibration and mechanical hysteresis & Preserve sensor position/direction and calibration; compare local response bandwidth \\
Resistive and fabric skins & Distributed contact and load patterns across multiple links & Drift, bending, loading history, nonuniform taxel geometry & Model contact regions and missing data; evaluate loads outside the instrumented region separately \\
Dynamic or event-driven readout & Contact transitions, vibration, changes exceeding a threshold & Threshold selection, sparse representation of sustained force & Report latency and false event rates; complement static load channels \\
Multimodal tactile interfaces & Joint local pressure, shear, vibration, mechanical or thermal cues & Synchronization, inconsistent sampling and different physical support & Retain modality-specific validity and uncertainty; ablate sensing separately from forecasts \\\bottomrule\end{tabularx}
\end{table*}

Force/torque measurements at the wrist are useful complements to local tactile arrays: the resultant wrench can constrain total load but cannot uniquely recover an arbitrary distribution of contact tractions. Whole-arm and whole-body sensing further changes the acquisition problem. When several links support one object, a sensor outside the load path may provide no evidence about local slip on an uninstrumented link. The morphology, coverage and coordinate frames should therefore be recorded with the training data.

\subsection{Representation learning and transfer}
The tactile data structure can be a taxel grid, a sparse graph, a set of contact points, a temporal signal or an image. The review by Albini et al.~\cite{albinidata} develops a taxonomy of these structures and connects them to hardware and downstream computation. The key distinction for world modeling is whether the representation preserves distinctions that influence the physical evolution of the object. A normalization that removes absolute pressure, for instance, may be advantageous for shape recognition but undermine force regulation. A model that aligns different sensing technologies in a common embedding cannot recover physical information absent from one of the modalities.

Sparsh \cite{sparsh} and subsequent multi-sensor studies \cite{anytouch,tacx} explore reusable tactile representations, including architectures beyond a single optical imager. Their contribution is complementary to transition modeling: they may reduce the cost of obtaining a physically useful representation, whereas learning the transition additionally requires time-aligned actions and contact histories. Cross-modal object recognition \cite{murali2022deep} provides an earlier example of transferring information across sensing and robots. Its endpoint is recognition rather than transferable interaction dynamics. Simulated-to-real image translation \cite{churchsim} addresses another component of the transfer problem. A model that operates on real sensor images after translation has not thereby demonstrated correct physical force predictions.

\subsection{Contemporary model families and their information flows}
Several recent architectures illustrate the distinctions in Table~\ref{tab:interfaces}. Dream-Tac \cite{dreamtac} joins action generation with visual and touch futures using contact-sensitive fusion. Tactile-WAM \cite{tactilewam} investigates asymmetric attention so that tactile signals inform action generation without indiscriminately mixing them into visual prediction. TacWAM \cite{tacwam} imposes an information boundary between future prediction tokens and the action branch during training. This is a useful experimental case because future-contact supervision can improve the representation of the current interaction even when the predicted tokens are not directly read for action generation. It is not equivalent to explicit candidate-rollout planning. TacForeSight \cite{tacforesight} predicts short-horizon tactile latents conditioned on wrist wrench, illustrating the complementary roles of global forces and local tactile observations.

HiTac-WAM \cite{hitac} organizes its forecasts around contact, deformation and slip risk, then uses those predictions to rank actions and monitor deviations from the selected reference. The preprint abstract reports averages of 31.1\% and 61.1\% for the comparison involving forecast-guided selection, and 72.2\% for its full system. These are relevant reported results; the complete comparison protocol, denominators and matching of training and timing resources require verification before these values can be assigned a primary evidence row. This distinction prevents a headline result from being counted as an independently matched future-contact intervention.

\begin{table*}[!t]
\caption{Representative predictive architectures and the scope of available comparator evidence. These contextual studies are not counted as matched forecast-removal contrasts.}
\label{tab:additional}
\centering\footnotesize
\begin{tabularx}{\textwidth}{@{}p{.18\textwidth}YYY@{}}\toprule
Study & Approach & Source-reported contribution & Scope of evidence \\\midrule
ACTP \cite{mandilactp} & Action-conditioned magnetic tactile signals & Prediction and slip inference on recorded real-robot interactions & Historical predictive baseline; comparison-level extraction deferred \\
Dream-Tac \cite{dreamtac} & Joint generation, contact-sensitive fusion & Action accuracy and computation results & Context; physical comparison not fully verified \\
TacWAM \cite{tacwam} & Mechanics-aware encoding and selective information flow & Training-time future-contact supervision; hardware task evaluation & Nested interventions retain future supervision; not a forecast-off comparison \\
Tactile-WAM \cite{tactilewam} & Asymmetric tactile attention & Architectural intervention and benchmark outcomes & Do not equate attention change with removal of forecasting \\
TacForeSight \cite{tacforesight} & Wrench-conditioned tactile latent foresight & Real-robot tasks and in-process disturbances & Complete comparison and timing details not extracted \\
HiTac-WAM \cite{hitac} & Hierarchical contact, deformation, slip prediction & Forecast-guided selection and reference-based correction & Abstract-level identification; full controls and trial units require confirmation \\\bottomrule\end{tabularx}
\end{table*}

\subsection{Uncertainty, physical consistency and learning data}
A deterministic forecast may average incompatible physical hypotheses: incipient slip and sticking, for example, can lead to distinct subsequent poses. Predictive distributions should preserve such alternatives where they change the manipulation decision. In addition to mean sensor error, evaluate whether forecast intervals have appropriate coverage under new actions, object conditions and hardware calibrations. For contact classification, prevalence, false-negative rates and precision--recall curves matter; a high average accuracy can mask poor detection of rare failure events. In continuous prediction, assess time-dependent bias and physical consistency against independently calibrated forces or contact geometry. A physically grounded model may benefit from explicit nonpenetration, balance or friction constraints, but the assumed model class and the limits of compliance must be stated rather than treating nominal constraints as exact contact laws.

Demonstration and simulation data can broaden the diversity of interactions, particularly unusual contact failures. Training trajectories should nevertheless record realized motion, local sensing, control limits and failure outcomes. If the behavior policy avoids high-load or uncertain contacts, a forecast learned from its data can be unreliable precisely in those regimes where alternatives would be evaluated. Simulated physical laws and sensor transfer must therefore be validated separately on real objects. Model-generated data should not be used as the sole reference for evaluating the same model. Offline model-assisted learning and online model-based control require different accounting of training data, inference computation and physical intervention budgets.

%% file: forecast_controls.tex
\begin{table*}[!t]
\caption{What the physical future-contact contrasts test. Equal policy/weights or equal hardware do not establish equal control resources. Task counts are groups of rollouts, not independent replications of policy training.}
\label{tab:controls}
\centering\footnotesize\setlength{\tabcolsep}{4pt}
\begin{tabularx}{\textwidth}{@{}p{.12\textwidth}YYY@{}}
\toprule
Source & Controls retained and intervention & Physical outcome and denominator & Supported attribution and remaining gap \\
\midrule
C6 TacPAC \cite{tacpac} & Live touch in the corrector and forecast-informed plan in both groups; predicted cache access changes. & 64\% vs 47\% task success; five tasks, 20 per condition/task. & Dependence on cache access. Other forecast routes remain. 30.4-ms expert pass is not measured mechanical response. \\
C7--C8 ForeTac \cite{foretac} & C7: current touch, proprioception, candidate actions, and guidance schedule retained; direct scorer vs explicit rollout. C8: fixed predictor and scorer, 16 vs 1 usable steps. & C7: 71.3\% vs 60.0\% task success (four tasks, 20 per method/task); C8: 85\% vs 60\% on wiping. & Choice of forecast interface or usable horizon. Not matched compute/training or independent damage evidence. \\
C9 DexTacWAM \cite{dextac} & Same live inputs and encoder; predicted latents vs direct conditioning in trained variants. & 74.7 vs 26.6 on four-task score scale. & Evidence about trained interface choice, not a binary success rate or an inference-only intervention. \\
C21 FeelWorld \cite{feelworld} & Forecasting in both arms; gate the future tactile objective to contact instead of applying it throughout. & Chip 82.5\% vs 47.5\%; 40 trials per task reported. & Value of when to apply the objective; not advantage over current-touch feedback. \\
C33 HapticWAM \cite{hapticwam,hapticrelease} & Same student weights, shared execution safeguards, zero clamp on generated contact; no live fingertip observations in either policy input. & Intact 21/30 vs reported zero-clamp 4/30; ten common starts per task. & Dependence on generated channel. Intervention logs not public; no separately tuned alternative, damage or forecast-accuracy claim. \\
C34 TouchWorld \cite{touchworld} & Current observations and subtask available; predicted visual and tactile goals are removed together. & Lower reported six-task success without goals; clean and human-perturbed conditions shown in Fig.~5. & Value of bundled goal interface. Does not isolate tactile prediction or establish a matched response budget. \\
C35 TouchCompass \cite{touchcompass} & Live touch retained; remove future-touch output/loss and module inputs; retrain affected modules. & Mixed four-task score 70.50 vs 34.25; gear assembly 17/20 vs 6/20. & Trained pathway contribution; not a same-checkpoint mask or optimized live-only controller. \\
\bottomrule
\end{tabularx}
\end{table*}

%% file: scale_audit.tex
\begin{table*}[!t]
\caption{Coverage by contact regime and the strongest contribution measured in the cited examples. The untested contrast is what would support an inference about forecast value at that scale.}
\label{tab:scaleaudit}
\centering\footnotesize
\begin{tabularx}{\textwidth}{@{}p{.17\textwidth}YYY@{}}
\toprule
Regime & What is measured & Stronger claim not established & Proposed comparator \\
\midrule
Gripper retention and in-hand pose & Shake retention and grip force can favor different controllers (C10). Die pose differs in a complete-control comparison (C11). & Better future-touch pathway at equal grip-force or damage constraint. & Same touch, action authority and force limit; report retention, pose, contact force and independently measured damage. \\
Non-prehensile push or wiping & Measured pushing error improves with estimated parameters (C12); wiping responds to forecast length (C8). & Identifiability of object parameters from any probe, or universal benefit of longer horizons. & Cross probe acquisition with fixed reference information and forecasting; report paired contact and task outcomes. \\
Distributed arm/chest grasp and support & Physical skin regulation and TACT modality variants (C29); admittance affects execution with predicted reference retained (C30). & Advantage of predicting action-dependent redistribution across contacts and supports. & On the same body, hold skin feedback and balance control fixed; compare current-state and forecast-assisted reference selection. \\
\bottomrule
\end{tabularx}
\end{table*}

%% file: research_agenda.tex
\section{Research Agenda}
\label{sec:agenda}
The central research problem is to connect learned interaction dynamics with mechanically informative exploration and timely control. The evidence identifies six priorities for moving from predictive representations toward dependable physical interaction.

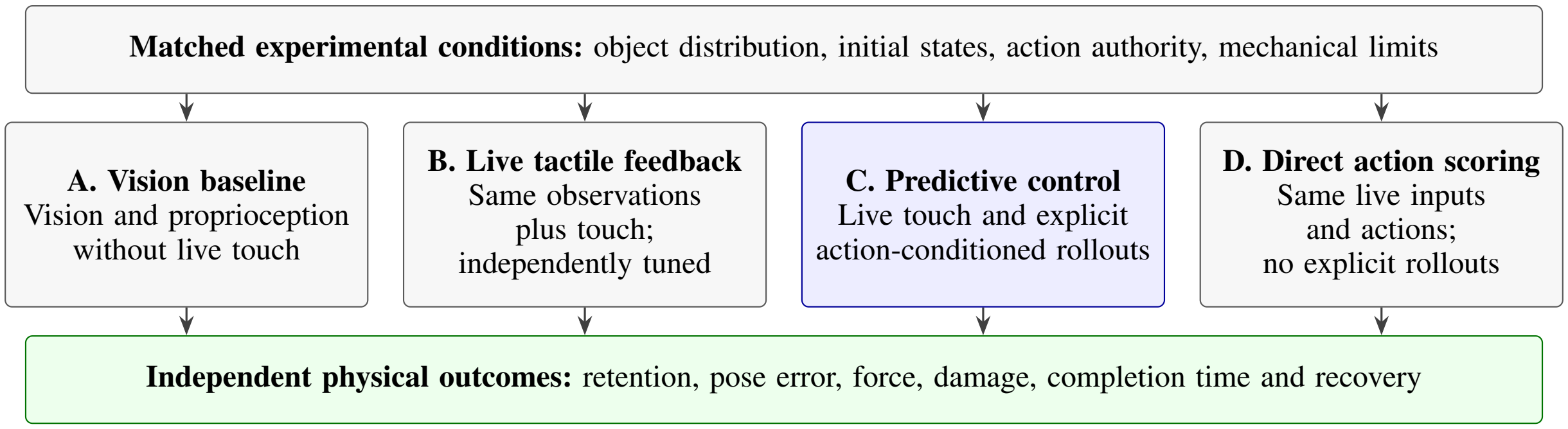
\begin{figure*}[!t]
\centering
\begin{tikzpicture}[
 >=Stealth,
 condition/.style={draw=black!65,rounded corners=2pt,align=center,text width=3.45cm,minimum height=19mm,inner sep=4pt,font=\small,fill=black!3},
 protocol/.style={draw=black!65,rounded corners=2pt,align=center,text width=15.4cm,minimum height=9mm,inner sep=3pt,font=\small,fill=black!3},
 arr/.style={->,semithick,draw=black!75}]
\node[protocol] (setup) at (6.15,1.7) {\textbf{Matched experimental conditions:} object distribution, initial states, action authority, mechanical limits};
\node[condition] (a) at (0,0) {\textbf{A. Vision baseline}\\Vision and proprioception\\without live touch};
\node[condition] (b) at (4.1,0) {\textbf{B. Live tactile feedback}\\Same observations plus touch;\\independently tuned};
\node[condition,fill=blue!7,draw=blue!60!black] (c) at (8.2,0) {\textbf{C. Predictive control}\\Live touch and explicit\\action-conditioned rollouts};
\node[condition] (d) at (12.3,0) {\textbf{D. Direct action scoring}\\Same live inputs and actions;\\no explicit rollouts};
\node[protocol,fill=green!7,draw=green!45!black] (out) at (6.15,-1.7) {\textbf{Independent physical outcomes:} retention, pose error, force, damage, completion time and recovery};
\foreach \n in {a,b,c,d}{
 \draw[arr] (\n.north |- setup.south)--(\n.north);
 \draw[arr] (\n.south)--(\n.south |- out.north);
}
\end{tikzpicture}
\caption{Proposed parallel benchmark conditions. A versus B tests the contribution of live tactile observations; B versus C evaluates the practical benefit of predictive control relative to an independently tuned live-feedback alternative; C versus D tests the value of an explicit rollout relative to direct action scoring. Match training and execution resources where feasible and disclose residual differences. A separate same-checkpoint forecast-masking experiment tests pathway dependence and is not equivalent to training an alternative policy. The conditions are conceptual experimental arms, not consecutive processing stages.}
\label{fig:design}
\end{figure*}

\subsection{Physical validity beyond sensory resemblance}
A sensory prediction may be visually or statistically plausible while violating load balance or contact mode. The evaluation of tactile world models should move beyond reproducing membrane appearances or classifying slip from the same labels used during training. Independent measurements of object motion, contact load and residual deformation should be obtained for deliberately varied mass, friction and stiffness. Physics-informed models should be compared both with unconstrained representations at matched data budgets and with simpler mechanics-based estimators. For a hybrid method, separately examine the contributions of the mechanical prior and the learned residual. Failure of the prior near mode transitions may be more consequential than a small average regression error.

\subsection{Interactive learning under partial observability}
Existing world-model datasets predominantly record the consequences of demonstrated or behavior-policy actions. A model used to select an informative probe must forecast outcomes of alternatives in a previously unseen interaction state. Active learning should test whether deliberately querying an uncertain regime improves a reusable model per physical trial; active perception should test whether the same query improves the current object's state estimate or the subsequent manipulation decision. These objectives can conflict. An exploratory command that reduces epistemic uncertainty about a new surface may be unnecessarily risky for a particular fragile object. Joint optimization of information and physical risk therefore requires an explicit representation of the task, uncertainty and permissible loads.

\subsection{Transfer across sensors, materials and embodiments}
Transfer experiments should independently vary sensor instance, transduction technology, skin mechanics, contact location, robot morphology and object properties. A transferable latent model does not imply a transferable action representation; one hand's feasible contacts may be unavailable to another. Target-sensor calibration and adaptation data should be counted as resources. The comparison should distinguish a frozen predictive model from a newly calibrated observation model and from a fully adapted control policy. Study progressive loss of sensing coverage, wear, drift and altered communications, with tactile feedback fallback or abstention when the state model becomes unreliable.

\subsection{Hierarchical prediction and time-critical correction}
A world model may predict the contact sequence needed for a grasp, while a local controller corrects unforeseen slip at a faster time scale. It is necessary to characterize the interaction between these layers: how stale a planned contact reference can become before correction is no longer sufficient, when to interrupt an action chunk, and when persistent mismatch should trigger replanning. Real-time comparisons should measure the distribution of physical response time under competing compute loads and multiple simultaneous sensing streams. Event-driven electronic skin and neuromorphic processing \cite{neuroskin,neurocompute} provide complementary approaches to resource-constrained sensing and inference. Their benefit for manipulation should be demonstrated through latency, energy and independently measured contact outcomes on the same platforms, not inferred from computational efficiency alone.

\subsection{Whole-body contact and changes in support}
Distributed touch provides a means of identifying changing contact topology across the hands, arms and torso. For carrying, pivoting, bracing and manipulation during locomotion, forecasts should account for support and balance as well as local contact forces. A useful evaluation would compare two candidate support transitions from the same initial conditions with identical local control and force constraints, then measure object pose, retention, distributed load and recovery. Replay on a fixed robot arm cannot establish feasibility of those transitions on a walking humanoid without accounting for the changing feasible wrench set and available support.

\subsection{A controlled benchmark for predictive contact}
A benchmark should make the source of a performance improvement identifiable rather than simply rank model size or success rate. Figure~\ref{fig:design} gives a proposed design. For each task, the vision/proprioception condition, tuned live-tactile condition and prediction-enabled condition should have the same object distribution and action constraints. A separately trained live-only policy answers a practical design question; a same-checkpoint forecast mask tests dependence on that trained pathway. These comparisons should be reported separately. An additional direct action scorer can test whether explicit rollouts are necessary. If active probing differs between methods, either hold the probe sequence fixed or vary the probing strategy as a separate factor.

The experimental outcomes should include retention, pose accuracy, completion time, force and independent damage assessment rather than a single aggregate reward. Record where prediction changes the chosen action and whether the physical response precedes the forecast event. Trials with a missed approach, intervention, abort or recovery should remain visible in the task denominator. The unit of statistical uncertainty is the independently sampled object, episode, training run or matched trial appropriate to the design, rather than correlated sensor frames. Such protocols would make it possible to establish the conditions under which predictive perception warrants its additional data, computation and control complexity.